\documentclass[10pt,twocolumn,letterpaper]{article}

\usepackage[margin=0.75in]{geometry}
\usepackage[T1]{fontenc}
\usepackage[utf8]{inputenc}
\usepackage{times}
\usepackage{graphicx}
\usepackage{amsmath,amssymb}
\usepackage{booktabs}
\usepackage{xcolor}
\usepackage{microtype}
\usepackage[hidelinks]{hyperref}
\usepackage{multirow}

\title{\vspace{-2em}What Breaks When Capabilities Compose?\\
       Conditioned Counting in Vision-Language Models}
\author{
  Shubham Joshi\textsuperscript{1} \quad
  Millie Pant\textsuperscript{1} \quad
  Kusum Deep\textsuperscript{2} \\[0.6em]
  \textsuperscript{1}Department of Applied Mathematics and Scientific Computing,
  Indian Institute of Technology Roorkee \\
  \textsuperscript{2}Department of Mathematics,
  Indian Institute of Technology Roorkee
}
\date{}

\begin{document}
\maketitle

\begin{figure*}[t]
  \centering
  \includegraphics[width=\textwidth]{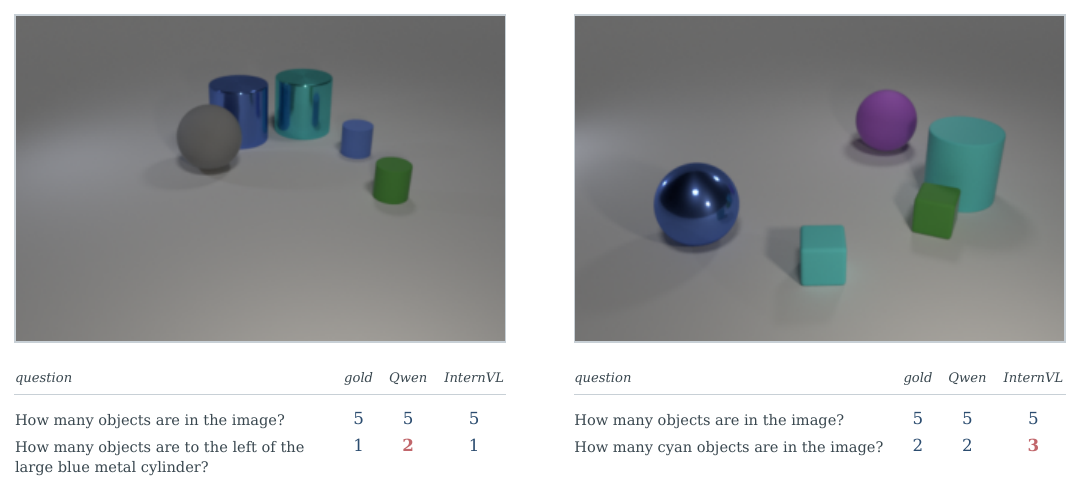}
\caption{\textbf{Conditioned counting fails where its components succeed.}
Two CLEVR scenes with model answers; incorrect answers in red. Both models
count the full scene correctly in each case, yet each fails when the same
count is restricted by a condition: Qwen2.5-VL-7B over-counts the objects
left of the large blue metal cylinder (left), and InternVL3.5-8B over-counts
the cyan objects (right). The failures are model- and condition-specific
rather than a general inability to count, and both are over-counts, matching
the error direction reported in Section~\ref{sec:intro}.}
\label{fig:teaser}
\end{figure*}

\begin{abstract}

Vision-language models (VLMs) excel at individual visual
reasoning tasks, yet their reliability under capability
composition remains unclear. We investigate conditioned
counting, which combines object enumeration with attribute
or spatial-relation recognition. We introduce an
independence-based interference measure and controlled
evaluations of constituent and combined capabilities.
Despite perfect unconditioned counting and near-perfect
predicate recognition, two of the  qualifying VLMs exhibit deficits
of up to $48.7$ percentage points relative to the independence
reference. Spatial relations incur substantial interference
in both models, whereas attribute interference varies
across architectures. Increasing scene density with
matched target-count distributions reveals further
degradation and model-dependent error patterns.
Explicit enumeration fails to consistently recover
performance, with errors arising in the generated
object lists rather than solely in arithmetic.
Causal activation patching reveals earlier declines
in image-token recovery under conditioning, but
the magnitude of this shift does not predict
interference. These findings expose a gap between
individual visual capabilities and their reliable
composition, establishing conditioned counting as
a controlled testbed for studying compositional
failures in VLMs.

\end{abstract}


\section{Introduction}
\label{sec:intro}
Vision-language models (VLMs) are typically evaluated and
interpreted one capability at a time. Benchmarks assess counting,
spatial reasoning, and attribute recognition separately, while
recent mechanistic studies have characterised the internal
processes underlying each capability
\cite{counting2026,spatial2026,objloc2026}. Yet success in
isolation does not establish whether these capabilities remain
reliable when they must operate together.

Conditioned counting provides a direct test of this distinction.
Questions such as ``How many red objects are there?'' or
``How many objects are left of the cube?'' require enumeration
together with attribute recognition or spatial reasoning. 
Figure~\ref{fig:teaser} shows two such failures: both models count every object in a scene correctly, yet each miscounts when the same scene is restricted by a condition---one on a spatial relation, the other on colour.
Although such compositional failures are documented in
existing benchmarks \cite{clevr,tallyqa,gqa,binding2024},
poor performance alone cannot distinguish limitations of
individual capabilities from failures arising when they are
combined.

We address this ambiguity through an independence-based
interference measure that compares conditioned-counting
accuracy with the product of independently measured component
accuracies. To make this comparison informative, we evaluate
predicate recognition using both existence and exhaustive
classification baselines, check for response bias, and apply
a pre-specified capability criterion before examining
composition. We then use count-matched CLEVR scenes to
investigate how interference varies with conditioning type
and scene density. Finally, motivated by recent work on
visual information transfer \cite{ebbflow2026}, we examine
whether compositional failures can be explained by changes
in when visual information leaves the image-token stream.

The main contributions of our work are as follows:
\begin{itemize}\itemsep1pt

\item \textbf{Controlled measurement of capability composition.}
We introduce an independence-based interference measure
and a count-matched evaluation of attribute- and
relation-conditioned counting, with separate component
baselines and a pre-specified model inclusion criterion.

\item \textbf{Characterisation of compositional failures.}
Despite near-perfect individual capabilities, conditioned
counting falls up to $48.7$ percentage points below the
independence reference. Relational conditioning incurs
substantial interference in both models we decompose, while
attribute interference varies across architectures. Density
scaling reveals additional degradation and model-dependent
error patterns, and explicit enumeration does not consistently
repair the failures.

\item \textbf{Mechanistic analysis of visual information transfer.}
Causal activation patching reveals that conditioning
advances the decline in image-token recovery across
both architectures, but the magnitude of this shift
does not predict compositional interference.
Attention knockout further suggests that visual
access is distributed across multiple layers
rather than concentrated in any single layer.

\end{itemize}

\section{Related Work}
\label{sec:related}

\paragraph{Mechanisms of individual visual capabilities.}
Recent mechanistic studies have investigated counting through
latent counters and structural shortcuts \cite{counting2026},
spatial reasoning through linearly encoded spatial IDs
\cite{spatial2026}, and object localisation through causal
interventions \cite{objloc2026}. Related work has examined
visual information flow across VLM layers
\cite{kaduri2025,bi2025}. These studies characterise
individual capabilities, whereas we investigate their
reliability when composed.

\paragraph{Compositional visual reasoning.}
CLEVR \cite{clevr}, GQA \cite{gqa}, and TallyQA
\cite{tallyqa} evaluate visual reasoning involving multiple
attributes, relations, and counting operations. Prior work
connects multi-object failures to representational interference
and feature binding \cite{binding2024}, while mechanistic
studies of language models investigate entity binding
\cite{feng2024}. Unlike these approaches, we separately
measure constituent capabilities and their conjunction,
allowing us to quantify deviations from an independence
reference under controlled, count-matched conditions.

\paragraph{Visual information transfer and causal analysis.}
Recent work identifies a task-dependent Visual Relay Window
and relates premature linguistic commitment to failures in
visually grounded generation \cite{ebbflow2026}. We test
whether a related explanation accounts for conditioned-counting
failures, using activation patching rather than attention
measurements alone. Unlike cross-dataset comparisons, our
experiments hold the counting task and target-count
distribution fixed while varying the conditioning predicate.
Although conditioning advances visual information transfer,
the shift does not predict the observed interference.
Our analysis builds on established activation-patching,
attention-knockout, and causal-attribution techniques
\cite{rome2022,wang2023,objloc2026,vig2020,zhang2024}.


\section{Experimental Framework}
\label{sec:setup}

\paragraph{Model configuration and inclusion.}
All models are evaluated using bfloat16, eager attention,
greedy decoding, and fixed prompt templates. Pilot experiments
showed that float16 altered near-ceiling accuracies by up to
six percentage points, motivating the use of bfloat16
throughout. To isolate compositional failure from limitations
of individual capabilities, we apply a criterion fixed before
the main experiments: models must exceed $90\%$ accuracy
on unconditioned counting and every condition-only baseline,
with yes-response rates within $[40\%,60\%]$ on balanced
binary tasks. Three of six screened models satisfy these
requirements (Table~\ref{tab:screen}).

\begin{table}[t]
\centering
\small
\begin{tabular}{@{}lccc@{}}
\toprule
Model & Counting & Baselines & Says-yes \\
\midrule
Qwen2.5-VL-7B  & 100.00 & 96.0--100.0 & 46.0--51.3 \\
InternVL3.5-8B & 100.00 & 95.7--100.0 & 46.3--50.3 \\
Pixtral-12B    & 98.57  & 95.0--100.0 & 49.0--50.7 \\
\midrule
InternVL3.5-4B & 86.00 & 90.3--100.0 & 50.0--58.3 \\
Qwen2.5-VL-3B  & 84.57 & 98.0--100.0 & 48.7--50.0 \\
LLaVA-1.5-7B   & 56.00 & 51.0--75.3  & 49.0--93.0 \\
\bottomrule
\end{tabular}
\caption{\textbf{Capability screening (\%).}
Only the first three models satisfy the inclusion criterion,
verified at the main testbed density (3--6 objects).
The remaining models fail the counting threshold;
LLaVA-1.5-7B also exhibits a strong affirmative bias.
Exclusion does not establish compositional interference.}
\label{tab:screen}
\end{table}

\paragraph{Controlled conditioned-counting testbed.}
We programmatically generate questions from the
$15{,}000$ CLEVR validation scenes using their ground-truth
scene graphs. Six task arms are evaluated: unconditioned
counting; four attribute conditions (colour, shape, size,
and material); and spatial-relation conditioning.
Relational anchors have unique four-attribute descriptions
to ensure unambiguous reference.

The five conditioned arms share identical ground-truth
count distributions, with counts capped at six.
Because unconditioned CLEVR scenes contain at least
three objects, direct cross-arm comparisons are restricted
to answers $3$--$6$. The testbed comprises $3{,}740$
questions over $3{,}382$ images, including $608$ questions
per conditioned arm, of which $100$ have zero qualifying
objects.

\paragraph{Measuring compositional interference.}
Let $a_{\text{count}}$, $a_{\text{cond}}$, and
$a_{\text{conj}}$ denote unconditioned counting,
condition-only, and conditioned-counting accuracies,
respectively. We define interference excess as
\begin{equation}
\Delta =
a_{\text{conj}} -
a_{\text{count}}a_{\text{cond}},
\label{eq:excess}
\end{equation}
where $\Delta<0$ indicates performance below the
independence reference. This measure provides a reference
for compositional interference rather than a causal estimate,
since component accuracies are measured on separate
evaluation items. For relational conditioning,
$a_{\text{cond}}=a_{\text{anchor}}a_{\text{rel}}$,
combining anchor identification and relation judgement.
We report $95\%$ question-level bootstrap confidence
intervals using $1{,}000$ resamples.

\paragraph{Condition-only baselines.}
We measure $a_{\text{cond}}$ using balanced binary tasks
that require no enumeration. The \emph{existence} baseline
tests whether a matching object is present, while the
\emph{exhaustive} baseline uses universal quantification
(e.g., ``Are all cubes red?'') to require classification
of every relevant object. Negative exhaustive examples
preferentially contain near-matches (mean matching
fraction $0.68$--$0.82$), limiting simple heterogeneity
shortcuts.

We use exhaustive accuracy when its yes-response rate
passes the $[40\%,60\%]$ bias check, otherwise reverting
to existence accuracy. This occurs for Qwen2.5-VL's
material condition (exhaustive yes-rate $33.7\%$).
The relational condition uses separate anchor-existence
and relation-judgement baselines because no equivalent
exhaustive formulation is available.

\section{Composition Costs More Than Its Parts}
\label{sec:behaviour}

\begin{figure*}[t]
\centering
\includegraphics[width=\linewidth]{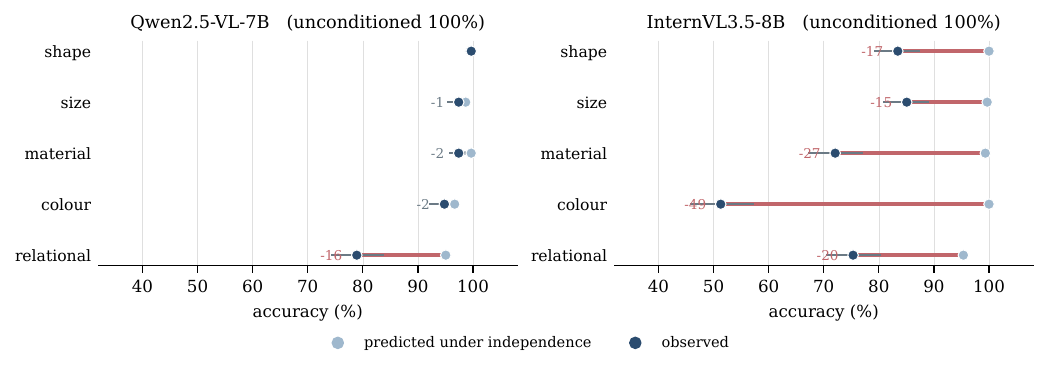}
\caption{\textbf{Composition costs more than its parts.}
Observed conditioned-counting accuracy (dark) versus
the independence reference (light), with their difference
indicating interference excess $\Delta$.
Both models achieve $100\%$ unconditioned counting
and $95$--$100\%$ condition-only accuracy.
Relational interference affects both models, whereas
attribute interference is architecture-dependent.
Error bars indicate $95\%$ bootstrap confidence intervals.
Count-matched answers $3$--$6$, $n=308$ per arm.}
\label{fig:interference}
\end{figure*}

\paragraph{Conditioning degrades otherwise reliable capabilities.}
The two models we decompose achieve 100\% unconditioned counting accuracy (Table~\ref{tab:screen}), yet their
performance deteriorates under conditioning.
Figure~\ref{fig:interference} and
Table~\ref{tab:excess} report the observed
conditioned-counting accuracy and interference excess.

\begin{table}[t]
\centering
\small
\begin{tabular}{@{}lrrr@{}}
\toprule
Arm & $a_{\text{conj}}$ & $a_{\text{cond}}$ & $\Delta$ \\
\midrule
\multicolumn{4}{@{}l}{\emph{Qwen2.5-VL-7B}, $a_{\text{count}}=100.00$} \\
shape      & 99.68 & 99.49 & $+0.18$ \\
size       & 97.40 & 98.67 & $-1.26$ \\
material   & 97.40 & 99.67$^{\dagger}$ & $-2.26$ \\
colour     & 94.81 & 96.67 & $-1.86$ \\
relational & 78.90 & 95.05$^{\ddagger}$ & $\mathbf{-16.15}$ \\
\midrule
\multicolumn{4}{@{}l}{\emph{InternVL3.5-8B}, $a_{\text{count}}=100.00$} \\
shape      & 83.44 & 100.00 & $-16.56$ \\
size       & 85.06 & 99.67 & $-14.60$ \\
material   & 72.08 & 99.33 & $-27.26$ \\
colour     & 51.30 & 100.00 & $\mathbf{-48.70}$ \\
relational & 75.32 & 95.35$^{\ddagger}$ & $-20.02$ \\
\bottomrule
\end{tabular}
\caption{\textbf{Conditioned-counting performance (\%).}
Conjunctive accuracy, condition-only accuracy, and
interference excess $\Delta$ (Eq.~\ref{eq:excess})
for count-matched answers $3$--$6$
($n=308$ per arm).
Condition-only accuracy uses the exhaustive baseline
except where marked:
$^{\dagger}$ existence baseline used after failing
the exhaustive bias check;
$^{\ddagger}$ anchor $\times$ relation baseline.}
\label{tab:excess}
\end{table}

\paragraph{The deficit persists despite strong component performance.}
Both models recognise attributes at $96$--$100\%$,
identify relational anchors at $100\%$, and judge
spatial relations at $95$--$96\%$ in isolation.
Their binary baselines exhibit no substantial
affirmative-response bias, while exhaustive
classification remains at $98.7$--$100\%$
where the bias check passes. Replacing existence
with exhaustive classification changes $\Delta$
by at most one percentage point in these cells.
Thus, the large observed deficits cannot be
readily attributed to poor isolated predicate
recognition, although the independence reference
does not establish a causal composition effect.

\paragraph{Interference depends on the conditioning operation.}
The two architectures exhibit markedly different
attribute-conditioning behaviour. Qwen2.5-VL
shows interference close to zero across all four
attributes ($+0.18$ to $-2.26$ points), whereas
InternVL3.5 incurs substantial deficits, ranging
from $-14.60$ points for size to $-48.70$ for
colour. Given the numerical sensitivity of
near-ceiling measurements
(Section~\ref{sec:limits}), we treat Qwen2.5-VL's
small attribute deficits cautiously rather than
as evidence of interference-free composition.

Relational conditioning, in contrast, produces
substantial interference in both models
($-16.15$ and $-20.02$ points).
Unlike attribute predicates, spatial relations
require identifying an anchor and evaluating
other objects relative to it. This additional
relational computation may interfere with
enumeration differently from attribute filtering,
although the present results do not establish
a specific mechanism.

\paragraph{Error direction and gold-zero controls.}
At the main testbed density, errors are predominantly
over-counts, particularly for InternVL3.5:
its colour arm produces $158$ over-counts
and no under-counts, while its relational arm
produces $84$ over-counts against $27$
under-counts. Qwen2.5-VL exhibits a weaker
asymmetry ($54$ versus $34$) on the relational
arm. This pattern is consistent with including
non-qualifying objects, rather than exclusively
missing valid ones; Section~\ref{sec:density}
examines how the error direction changes
with scene density.

Gold-zero questions provide a complementary
control: when no object satisfies the condition,
the correct answer is zero. Both models achieve
$98$--$100\%$ accuracy on attribute gold-zero
items and $91$--$93\%$ on relational items.
Thus, the main deficits do not arise simply
from an inability to reject conditions with
no matching objects.

\paragraph{Corroboration on natural images.}
We additionally evaluate TallyQA \cite{tallyqa},
where complex questions involve attribute and
relational constraints. On count-matched simple
and complex questions, Qwen2.5-VL accuracy drops
from $88.83\%$ to $72.17\%$ (gap $16.67$ points,
$95\%$ CI $[12.17,21.17]$). Restricting to
answers $\geq 2$ increases the gap to $22.09$
points (CI $[11.66,31.92]$). LLaVA-1.5-7B,
excluded from the principal interference analysis,
shows a corresponding gap of $22.67$ points
(CI $[17.83,28.33]$).

These results provide complementary evidence
beyond synthetic scenes. However, TallyQA's
simple and complex questions also differ in
phrasing and provenance, so this comparison
does not isolate composition as cleanly as
our controlled CLEVR evaluation.

\section{Interference Grows with Scene Density}
\label{sec:density}

The near-zero attribute interference of Qwen2.5-VL-7B in
Section~\ref{sec:behaviour} is ambiguous: it may indicate that
composition is nearly free, or only that performance was measured
at ceiling. We test this by varying scene density while holding the
conditioned-counting task fixed.

\paragraph{Design.}
We rebuild the CLEVR testbed over scenes binned by total object
count ($3$--$5$, $6$--$7$, and $8$--$10$ objects) and count-match
across \emph{bin $\times$ arm} cells rather than across arms alone.
Each conditioned cell in every density bin therefore has the same
gold-answer distribution (answers $1$--$3$, $809$ items per arm
per bin), so only the number of distractors varies. Gold-zero
items are sampled separately, with up to $120$ per arm per bin.
The unconditioned arm cannot be matched across bins because its
gold answer is the scene size itself, so it is reported only as
context. The full testbed contains $16{,}398$ questions.
Pixtral-12B also satisfies the inclusion criterion
(Table~\ref{tab:screen}) and enters with the density and enumeration experiments; Table~\ref{tab:excess} reports the two models screened first.

\begin{figure*}[t]
  \centering
  \includegraphics[width=\textwidth]{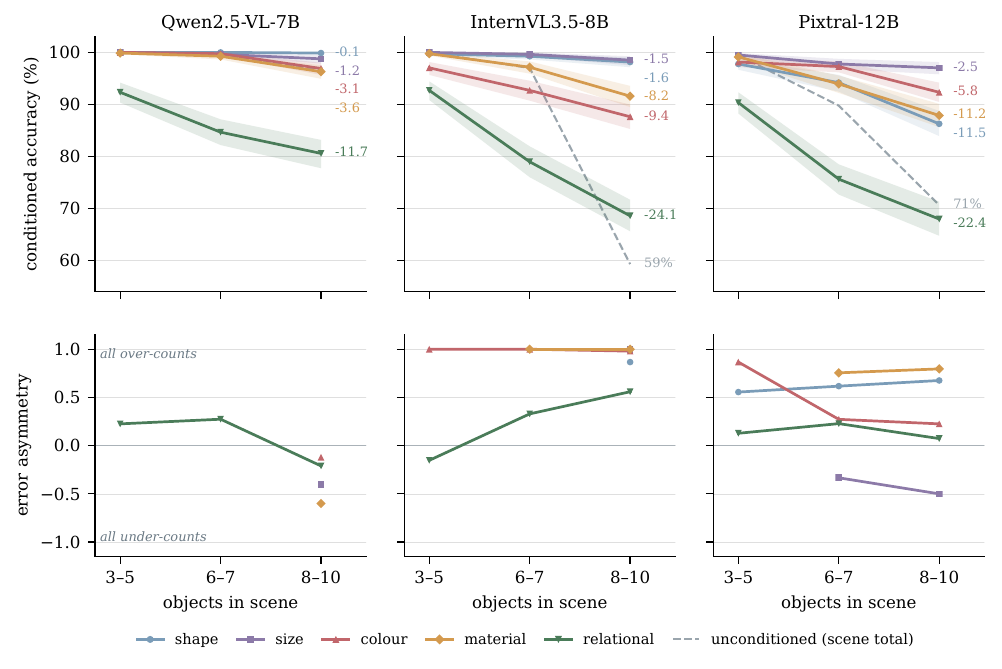}
  \caption{\textbf{Interference grows with scene density, and the models
fail in different directions.}
\emph{Top:} conditioned accuracy by scene size. Every bin has the same
gold-answer distribution by construction, so only the number of
distractors varies. Labels give the change from the sparsest to the
densest bin; bands are bootstrap 95\% CIs; the grey dashed line is
unconditioned counting.
\emph{Bottom:} error asymmetry,
$(\mathrm{over}-\mathrm{under})/(\mathrm{over}+\mathrm{under})$.
At the densest bin Qwen2.5-VL-7B under-counts, InternVL3.5-8B
over-counts on every arm, and Pixtral-12B mixes the two; the relational
arm reverses direction with density in the first two models, in
opposite senses. Cells with fewer than ten errors are omitted.}
  \label{fig:density}
\end{figure*}

\paragraph{Conditioned accuracy declines with density.}
Figure~\ref{fig:density} shows density-dependent
degradation across the evaluated models. For
Qwen2.5-VL-7B, material and colour decline by
$3.58$ and $3.09$ points, respectively, while
shape remains nearly unchanged. InternVL3.5-8B
shows larger declines on colour ($-9.39$) and
material ($-8.16$), whereas Pixtral-12B declines
most on shape ($-11.50$) and material ($-11.25$).
Relational conditioning exhibits the largest
decline in all three models ($-11.74$, $-24.10$,
and $-22.37$ points, respectively).

Thus, Qwen2.5-VL-7B's near-zero attribute
interference in Table~\ref{tab:excess} partly
reflects ceiling performance at low density.
The magnitude of degradation is also
attribute- and architecture-dependent.
Full confidence intervals are reported
in the supplementary material.

\paragraph{Density sensitivity does not simply track counting ability.}
At $8$--$10$ objects, unconditioned counting differs sharply across
models: Qwen2.5-VL-7B reaches $96.56\%$, Pixtral-12B $70.67\%$, and
InternVL3.5-8B $59.33\%$. The density effect on conditioned counting
does not follow this ordering. Averaged across the four attribute
arms, the decline is $-2.0$ points for Qwen2.5-VL-7B, $-7.8$ for
Pixtral-12B, and $-5.2$ for InternVL3.5-8B. Thus, weaker counting
alone does not determine how strongly composition degrades.

\paragraph{Error direction is model-dependent.}
Figure~\ref{fig:density} (bottom) shows that the direction of the
errors differs across models. At $8$--$10$ objects,
InternVL3.5-8B over-counts on every attribute arm,
Qwen2.5-VL-7B under-counts on all measurable arms, and Pixtral-12B mixes
the two patterns, over-counting shape ($+0.68$), material
($+0.80$), and colour ($+0.23$) while under-counting size
($-0.50$). The predominantly over-counting behaviour observed in
Section~\ref{sec:behaviour} is therefore not a universal property of
conditioned counting, but depends on both the model and the density
regime.

\paragraph{Qwen2.5-VL-7B retains both components in the dense regime.}
For Qwen2.5-VL-7B at $8$--$10$ objects, unconditioned counting
remains high ($96.56\%$), and gold-zero accuracy is $100\%$ on every
attribute arm. The model can therefore still count dense scenes and
still reject conditions with no satisfying object, yet it under-counts
the conditioned subset. This pattern points to missed qualifying
objects rather than a generic tendency toward smaller answers.

We do not report $\Delta$ for this experiment. Computing
Eq.~\ref{eq:excess} would require condition-only accuracies measured
at the same densities, while the unconditioned arm has a different
gold-answer range in the dense bin. The density comparison is instead
interpreted internally: the counting task is fixed by construction,
and only the number of distractors changes.

\paragraph{The same inference does not hold for the other two models.}
InternVL3.5-8B drops to $59.33\%$ unconditioned counting in the
densest bin, with $366$ over-counts and no under-counts, while
Pixtral-12B drops to $70.67\%$, with $234$ over-counts and
$30$ under-counts. Their conditioned errors are therefore confounded
with broader failures on dense scenes. Their relational gold-zero
accuracy also degrades, from $100\%$ to $83.33\%$ for InternVL3.5-8B
and from $93.33\%$ to $75.00\%$ for Pixtral-12B, compared with
$95.83\%$ for Qwen2.5-VL-7B. For these two models, the relational
predicate itself deteriorates under density, not only its composition
with counting.

\section{Diagnosing Conditioned Counting Failures}
\label{sec:probes}

Section~\ref{sec:density} identifies a regime
where Qwen2.5-VL-7B retains strong unconditioned
counting and gold-zero accuracy but under-counts
conditioned subsets. We probe whether explicitly
enumerating qualifying objects repairs this failure.

\paragraph{Hypothesis and pre-specified prediction.}
If conditioned under-counting reflects missed qualifying
objects, explicitly listing them before counting might
recover some of the deficit. We predicted a larger
decomposition benefit for Qwen2.5-VL-7B than for
InternVL3.5-8B, whose dense-scene errors are confounded
with poor unconditioned counting ($59.33\%$) and a strong
over-counting bias. Our pre-specified comparison was the
between-model interaction in decomposition benefit,
rather than either model's improvement alone.

\paragraph{Experimental design.}
We compare three prompts on identical questions from
the densest bin: \emph{baseline}, the original counting
prompt; \emph{control}, a length-matched instruction
encouraging care without prescribing a strategy; and
\emph{decompose}, which requests a list of qualifying
objects followed by their count. We evaluate
unconditioned, colour, material, and relational questions
($300$ per arm), paired across prompts and models.
Responses without an identifiable final count are
marked unparsed rather than inferred from list indices.

\begin{table}[t]
\centering
\caption{\textbf{Effect of explicit enumeration.}
Accuracy (\%) across baseline, length-matched control,
and decomposition prompts in the $8$--$10$ object bin
($n=300$ questions per cell), evaluated over parsed
responses. $^{\ast}$Pixtral-12B rarely follows the
decomposition instruction on colour ($0\%$ listed)
or relational questions ($3\%$ listed); those values
do not measure successful decomposition.}
\label{tab:intervention}

\small
\resizebox{\columnwidth}{!}{%
\begin{tabular}{@{}llrrr@{}}
\toprule
Model & Arm & Baseline & Control & Decompose \\
\midrule
\multirow{4}{*}{Qwen2.5-VL-7B}
 & unconditioned & 96.00 & 97.00 & 73.22 \\
 & colour        & 95.67 & 96.00 & 85.00 \\
 & material      & 94.67 & 94.33 & 86.67 \\
 & relational    & 76.00 & 78.00 & 64.00 \\
\midrule
\multirow{4}{*}{InternVL3.5-8B}
 & unconditioned & 60.00 & 61.67 & 80.33 \\
 & colour        & 85.67 & 82.00 & 90.64 \\
 & material      & 91.67 & 90.67 & 95.32 \\
 & relational    & 68.33 & 68.00 & 59.20 \\
\midrule
\multirow{4}{*}{Pixtral-12B$^{\ast}$}
 & unconditioned & 72.33 & 71.00 & 75.33 \\
 & colour        & 91.00 & 91.67 & 92.00 \\
 & material      & 86.33 & 88.33 & 88.33 \\
 & relational    & 66.00 & 68.00 & 71.33 \\
\bottomrule
\end{tabular}%
}
\end{table}

\paragraph{Explicit enumeration does not repair the deficit.}
Contrary to our prediction, decomposition reduces
conditioned-counting accuracy by $10.22$ points
($95\%$ CI $[-13.33,-7.33]$) for Qwen2.5-VL-7B,
while producing little aggregate change for
InternVL3.5-8B ($-0.22$ points,
$[-3.23,+2.90]$). The between-model interaction
(InternVL3.5 minus Qwen2.5-VL) is $+10.03$
points ($[+6.13,+14.16]$), opposite to the
pre-specified prediction. The length-matched
control changes accuracy by only $+0.67$ and
$-1.67$ points, respectively, suggesting that
instruction length alone does not explain the
decomposition effect.

The response to decomposition also depends on the
conditioning type. For InternVL3.5-8B, it improves
colour ($+4.97$) and material ($+3.65$) but harms
relational counting ($-9.13$); Qwen2.5-VL-7B also
degrades on relations ($-12.00$). Thus, explicitly
separating enumeration from counting does not
consistently address relational failures.

\paragraph{Compliance and exploratory observations.}
Qwen2.5-VL-7B and InternVL3.5-8B follow the
enumeration instruction on $97$--$100\%$ of
items, whereas Pixtral-12B frequently fails
to comply, limiting interpretation of its
results. On unconditioned counting,
decomposition improves InternVL3.5-8B by
$20.33$ points but reduces Qwen2.5-VL-7B
accuracy by $22.78$ points. This exploratory
contrast suggests that explicit enumeration
can help weaker counting processes while
disrupting stronger ones, but does not
establish a general relationship.

\paragraph{Enumeration errors versus arithmetic errors.}
Among responses containing a list, the final stated
count matches the number of listed objects in
$86.0\%$ of Qwen2.5-VL-7B responses and
$81.6\%$ of InternVL3.5-8B responses. However,
the lists contain an incorrect number of objects
in $29.0\%$ and $33.3\%$ of cases, respectively.
These results suggest that generating the
qualifying-object enumeration is a substantial
source of error, rather than arithmetic over
the generated list alone. They do not, however,
uniquely identify the underlying perceptual or
binding mechanism.

\section{Mechanistic Analysis of Compositional Interference}
\label{sec:patching}

We investigate whether conditioned-counting failures arise
from changes in how visual information propagates through
the language model. Motivated by the visual relay hypothesis
\cite{ebbflow2026}, we use causal activation patching to
examine when visual information ceases to be recoverable
from image-token representations, and whether this timing
predicts compositional interference.

\subsection{Causal Patching Methodology}

\paragraph{Recovery metric.}
We use activation patching with a logit-difference
readout \cite{rome2022,wang2023}. Given clean and
corrupted runs with different correct answers
$g_{\text{clean}}$ and $g_{\text{corrupt}}$, we define
$\mathrm{LD}=\ell_{g_{\text{clean}}}
-\ell_{g_{\text{corrupt}}}$,
where $\ell_g$ denotes the output logit for answer $g$.
Patching the clean residual-stream activation into
the corrupted run yields the normalized recovery
\begin{equation}
R =
\frac{\mathrm{LD}_{\text{patched}}
-\mathrm{LD}_{\text{corrupt}}}
{\mathrm{LD}_{\text{clean}}
-\mathrm{LD}_{\text{corrupt}}}.
\label{eq:recovery}
\end{equation}
Thus, $R$ measures the fraction of the clean--corrupt
logit difference restored by the intervention.
Answers $0$--$6$ correspond to single tokens in
both model tokenizers.

\paragraph{Minimal pairs and validation.}
We construct two complementary intervention families.
\emph{Text-varying pairs} hold the image fixed while
changing one question token, isolating information
associated with the condition. \emph{Image-varying pairs}
hold the question fixed while changing the scene,
allowing us to probe the contribution of image-token
representations. Pairs have different correct answers
separated by at least two, with both answers in range
$[1,6]$, and verified token alignment.

Image-varying pairs cover unconditioned, colour,
shape, and relational counting, with matched
ground-truth count distributions. We patch image
positions in coarse groups to accommodate the large
number of visual tokens. The implementation passes
identity and null-intervention controls: expected
recovery is approximately $1$ at identity sites
and $0$ at unrelated positions. Full pair counts,
alignment checks, and validation results are
provided in the supplementary material.

\subsection{Conditioning Advances the Visual Handoff}

We first examine the text-varying interventions.
The condition token loses recoverable information
about condition presence earlier than about its
specific value. Presence information crosses
$R=0.5$ at layers $11$ and $13$ in Qwen2.5-VL
and InternVL3.5, respectively, whereas colour
and shape values persist until layers $15$--$19$.
This separation occurs at similar relative
network depths, although the two attribute values
do not separate consistently across models.
Detailed results are provided in the
supplementary material.

\begin{figure*}[t]
  \centering
  \includegraphics[width=\linewidth]{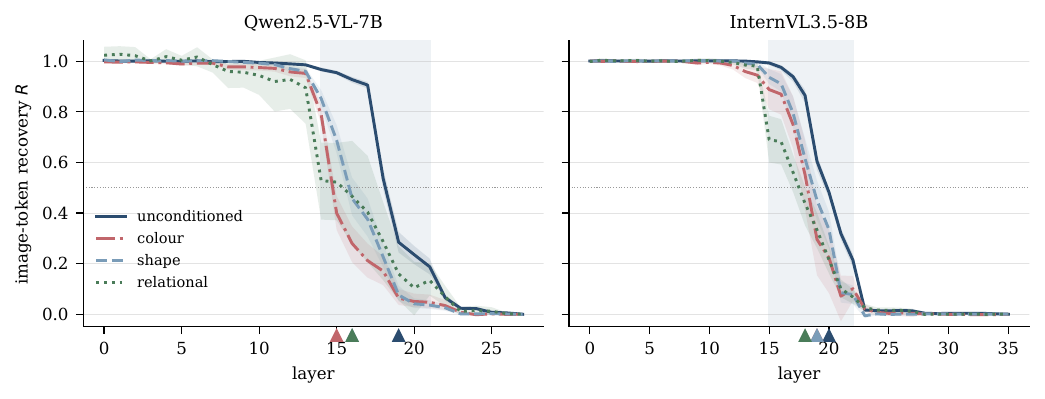}
  \caption{\textbf{Conditioning advances the visual handoff.}
  Normalized logit-difference recovery $R$ from
  image-token patching across transformer layers.
  Shading indicates the handoff window, triangles
  mark the $R=0.5$ crossings, and bands show
  $95\%$ bootstrap confidence intervals.
  Conditioned arms exhibit earlier declines in
  image-token recovery than unconditioned counting
  in both architectures.}
  \label{fig:handoff}
\end{figure*}

Image-varying patching shows earlier declines in
image-token recovery under conditioning
(Figure~\ref{fig:handoff}). The $R=0.5$
crossing moves from layer $19$ to $15$--$16$
in Qwen2.5-VL and from layer $20$ to
$18$--$19$ in InternVL3.5. Window-averaged
recovery differences confirm the shift across
all conditioned arms. Exact measurements
are provided in the supplementary material.

\subsection{Handoff Timing Does Not Explain Interference}

\begin{figure}[t]
  \centering
  \includegraphics[width=\linewidth]
    {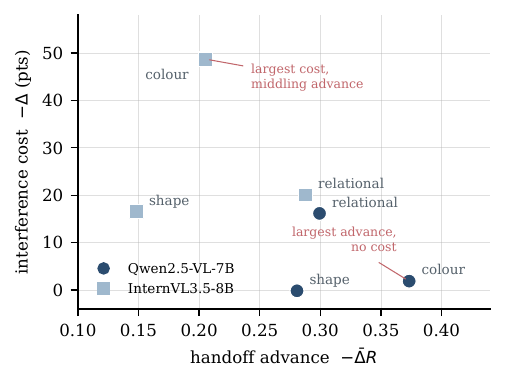}
  \caption{\textbf{Handoff advance does not predict
  interference cost.}
  Each point represents a conditioning arm in
  one model. Larger reductions in image-token
  recovery do not consistently correspond to
  larger interference deficits. Qwen2.5-VL's
  colour arm shows a large handoff advance
  with little interference, whereas
  InternVL3.5's colour arm exhibits the
  largest interference without the largest
  handoff advance.}
  \label{fig:timing}
\end{figure}

If earlier visual handoff were sufficient to
explain compositional interference, conditioning
arms with larger advances should exhibit larger
accuracy deficits. Figure~\ref{fig:timing}
shows that this relationship does not hold
consistently in either architecture.

For Qwen2.5-VL, colour exhibits the largest
window-averaged recovery reduction
($\bar{\Delta}R=-0.373$), yet its interference
is only $-1.86$ points. Relational conditioning
incurs a substantially larger deficit
($-16.15$ points) despite a smaller recovery
reduction. For InternVL3.5, relational
conditioning produces the largest recovery
reduction ($-0.288$), while colour exhibits
the largest interference ($-48.70$ points)
with a smaller reduction ($-0.205$).

The same lack of correspondence appears when
handoff timing is measured by the $R=0.5$
crossing rather than window-averaged recovery.
Thus, conditioning consistently changes the
measured visual information pathway, but
the magnitude of this change does not
explain the observed interference.
This constrains the premature-commitment
hypothesis without ruling out other
timing-dependent mechanisms.

\subsection{Visual Access Is Distributed Across Layers}

We further examine the visual pathway using attention knockout on
Qwen2.5-VL, blocking attention from post-image text positions to image
tokens. Blocking every head across the full ten-layer handoff window
removes 80.5\% of the answer signal, whereas blocking every head within
a single layer of that window leaves the answer essentially intact.
This is consistent with visual access distributed across layers rather
than concentrated in any one layer. We did not perform an exhaustive
sweep over individual heads, compensatory effects remain possible, and
the analysis is limited to one model, so we treat this as suggestive
rather than established.

\section{Discussion and Limitations}
\label{sec:limits}

\paragraph{Interpretation of the findings.}
Our results reveal substantial failures in composing
otherwise reliable visual capabilities. Interference
varies across predicates, architectures, and scene
densities, while explicit enumeration provides no
consistent remedy. Although conditioning advances
image-token recovery decline, this shift does not
predict interference, leaving its underlying
mechanism unresolved.

\paragraph{Limits of the independence reference.}
Equation~\ref{eq:excess} compares conjunctive accuracy
with the product of component accuracies measured on
different evaluation items. This independence reference
is not a causal estimate of composition cost and assumes
comparable task difficulty. Our exhaustive baselines reduce
the mismatch in predicate demands, changing $\Delta$ by
at most one percentage point in cells that pass the bias
check. Nevertheless, evaluating both components on the
same images as their corresponding conjunctive questions
would provide a stronger control. The density experiment
offers complementary evidence without relying on this
independence reference.

\paragraph{Numerical sensitivity and evaluation range.}
Near-ceiling interference estimates are sensitive to
numerical configuration. In pilot experiments, switching
from bfloat16 to float16 changed Qwen2.5-VL's colour
interference from $-1.86$ to $-10.70$ points, motivating
our consistent use of bfloat16. Density scaling addresses
the ceiling concern, but evaluates conditioned counts
only in the range $1$--$3$ and scenes containing at most
ten objects. Whether degradation continues at larger
counts or densities remains unresolved.

\paragraph{Scope and mechanistic limitations.}
Three models satisfy our capability criterion, spanning 7--12B, which still limits conclusions about larger models and other architectures. Our controlled experiments
primarily use CLEVR, while TallyQA provides a less
controlled natural-image comparison. The relational
condition lacks an exhaustive baseline and involves
longer questions and repeated anchor descriptions.
Attention knockout was performed only on Qwen2.5-VL,
and the handoff threshold summarizes a gradual recovery
curve rather than identifying a discrete transfer event.
Consequently, the observed timing shift and distributed
visual access do not establish a unique causal mechanism
for compositional interference.

\section{Conclusion}

We investigated the reliability of composing visual
capabilities through conditioned counting. Despite
near-perfect constituent performance, two of the qualifying
VLMs exhibit deficits of up to $48.7$ percentage
points relative to an independence reference.
Interference depends on conditioning type and
architecture, intensifies with scene density,
and is not consistently repaired by explicit
enumeration.
Causal activation patching reveals earlier declines
in image-token recovery under conditioning, but
their magnitude does not predict interference.
Together, these findings establish conditioned
counting as a controlled testbed for investigating
compositional failures and motivate further causal
studies of predicate--object binding.

\bibliographystyle{ieeetr}
\bibliography{main}

\end{document}